\documentclass[10pt,twocolumn,letterpaper]{article}

\usepackage[pagenumbers]{wacv}

\usepackage{graphicx}
\usepackage{multirow}
\usepackage{amsmath}
\usepackage{amssymb}

\newcommand{\todo}[1]{}
\newcommand{\TODO}[1]{}

\definecolor{linkblue}{rgb}{0.21,0.49,0.74}
\usepackage[pagebackref,breaklinks,colorlinks,allcolors=linkblue]{hyperref}

\makeatletter
\patchcmd{\@maketitle}{\vskip .375in}{\vskip 0.1in}{}{\PackageError{main}{patch failed}{}}
\patchcmd{\@maketitle}{\vspace*{24pt}}{\vspace*{12pt}}{}{\PackageError{main}{patch failed}{}}
\makeatother

\title{A Transfer Learning Framework for Cross-Lingual Visual Speech Recognition with Script-Aware Transliteration}

\author{
Chowdhury Isfatul Karim \quad
Animesh Bhattacharjee$^{*}$ \quad
Md Golam Tawhid Fahad \quad
Md Rafid Khan\\
Rawhatur Rabbi \quad
Md Nafiz Ishtiaque Mahee \quad
Aniqua Nusrat Zereen\\[10pt]
Department of Computer Science and Engineering, Brac University\\
{\small $^{*}$Corresponding author: \texttt{animesh.bhattacharjee@g.bracu.ac.bd}}\\[-14pt]
}

\begin{document}
\maketitle
\begin{abstract}
Visual speech recognition (VSR) has advanced rapidly for Latin-script languages with abundant labeled video, yet non-Latin scripts such as Bengali and Arabic remain underserved due to data scarcity and native Unicode labels that inflate the decoder output space and couple visual learning to script-specific tokenization rather than articulatory content. We present a systematic, reproducible study of cross-lingual VSR transfer with script-aware transliteration, adapting a Visual Efficient Conformer encoder initialized from an LRS2-trained checkpoint to Arabic (Lip Reading in the Wild-Arabic, LRW-AR) and Bengali (LipBengal) under a single fixed protocol. Native labels are normalized to Latin transliterations via finite-state transducers, aligning the label space so that one pretrained visual encoder transfers across two typologically distinct scripts without architectural change. Across controlled ablations of transfer strategy, encoder freezing, learning rate, and preprocessing, the fully optimized model reaches 79.77\% accuracy (20.23\% word error rate, WER) on LRW-AR and 45.83\% accuracy (54.19\% WER) on LipBengal; the correct word appears within the top-10 predictions for 94.64\% of LRW-AR and 74.73\% of LipBengal test clips. Our analysis yields actionable guidelines for low-resource, non-Latin VSR: transfer visual frontends rather than language-specific decoders, prioritize learning-rate tuning over encoder-freezing schedules, and invest in script-aware preprocessing, which alone reduces Bengali WER by 35 points before any architectural change. We further provide a structured error analysis (viseme ambiguity, short-word CTC segmentation, and recoverable top-$K$ rankings) and real-time inference measurements, establishing, to our knowledge, the first visual-only transfer benchmarks on both datasets and supporting inclusive captioning for underserved language communities.
\end{abstract}

\section{Introduction}
\label{sec:intro}

Visual speech recognition (VSR), or lip reading, transcribes spoken content from lip movements alone.
It supports communication for deaf and hard-of-hearing users, enables speech interfaces in noisy environments, and complements audio ASR when microphones are unavailable or unreliable~\cite{chung2017lip,afouras2018lrs3}.
Despite decades of progress, practical VSR coverage remains skewed toward English: state-of-the-art systems trained on LRW~\cite{chung2016lipreading}, LRS2~\cite{chung2017lip}, and LRS3~\cite{afouras2018lrs3} achieve strong performance on Latin-script broadcast news, yet accuracy degrades sharply when the same architectures are applied to non-Latin languages without re-engineering~\cite{kondo2024inter,kim2024lip}.
For Bengali ($\sim$265M native speakers, the seventh most spoken language~\cite{sahed2025lipbengal}) and Arabic ($\sim$400M), no community-standard VSR benchmark comparable to LRW existed until recently~\cite{sahed2025lipbengal,daou2025cross}.
This linguistic gap is not merely an engineering inconvenience: it excludes large populations from assistive captioning, silent communication, and privacy-preserving interfaces that hearing-majority languages already enjoy.

Three structural barriers explain why cross-lingual VSR remains underdeveloped.
\textbf{Data scarcity.} Annotated lip-reading video for non-English languages is orders of magnitude smaller than LRS-scale English corpora; LipBengal provides $\sim$20 training clips per word class versus LRW-AR's $\sim$160~\cite{sahed2025lipbengal,daou2025cross}.
\textbf{Orthographic complexity.} Bengali Brahmic script uses conjunct consonants, dependent vowel signs, and a large grapheme inventory; Arabic abjad omits short vowels and relies on diacritics rarely present in broadcast captions.
Training CTC decoders directly on native Unicode inflates output spaces, sparsifies supervision, and couples visual features to script-specific tokenization rather than articulatory content~\cite{fatema2024ipa}.
\textbf{Evaluation fragmentation.} Prior transfer-learning studies focus on intra-script pairs (English--French, English--Japanese)~\cite{manescu2023end,kim2024lip,prajwal2025scaling}; controlled comparisons of preprocessing, transfer strategy, and optimization for \emph{cross-lingual} adaptation (Latin source $\rightarrow$ Brahmic/Semitic target) are scarce, making it unclear which design choices practitioners should prioritize.

Transfer learning from high-resource English models offers a pragmatic path forward~\cite{prajwal2025scaling,yeo2024visual,burchi2023avec}.
The articulatory hypothesis, that lip dynamics are largely script-independent while decoding is script-specific, motivates freezing or fine-tuning shared visual encoders while adapting target vocabularies.
However, this hypothesis has not been stress-tested under a unified protocol spanning morphologically distant scripts with explicit preprocessing ablations, failure-mode analysis, and reproducible hyperparameter grids.
Without such a benchmark, researchers cannot distinguish whether poor Bengali performance stems from insufficient data, inappropriate transfer schedules, or inadequate script normalization.

We address this gap with a reproducible study built on the Visual Efficient Conformer (Visual-CE) architecture~\cite{burchi2023avec}, comparing transfer strategies, FST-based script normalization, and hyperparameters on LipBengal and LRW-AR under identical preprocessing and training codepaths.
Unlike prior cross-lingual work that studies audio or audio-led audio-visual ASR, where acoustic features carry the primary signal, our setting is visual-only, and the source/target script mismatch breaks the standard assumption that source and target share a phoneme inventory.
Our contributions are:
\begin{itemize}
    \item \textbf{The first systematic visual-only transfer study} (to our knowledge) from an English-pretrained encoder to two typologically distinct non-Latin scripts (Brahmic Bengali, Semitic Arabic), with component-level evidence; we are not aware of prior cross-lingual VSR work that reports visual-only transfer results on either benchmark.
    \item \textbf{Transliteration-based label-space alignment}: a finite-state-transducer pipeline (Bengali romanization, Arabic Arabish) that lets a single pretrained visual encoder transfer across both scripts without architectural change, decoupling visual learning from script-specific Unicode tokenization.
    \item \textbf{Calibrated training guidelines} for high-resource (LRW-AR) and low-resource (LipBengal) regimes, from controlled ablations over transfer strategy, encoder freezing, learning rate, and preprocessing: transfer visual frontends not language-specific decoders; prioritize learning-rate tuning over encoder-freezing schedules; invest in script-aware preprocessing (35-point Bengali WER reduction before any architectural change).
    \item \textbf{Structured error analysis} isolating viseme ambiguity, short-word CTC segmentation failures (e.g., \textit{ada}/\textit{dada}), and recoverable near-miss top-$K$ rankings, with real-time latency measurements ($<$4\,ms per clip on RTX~3060) contextualizing deployment feasibility.
\end{itemize}

\section{Related Work}
\label{sec:related}

\textbf{Visual speech recognition.}
Early neural VSR used CNN--RNN hybrids: LipNet~\cite{assael2016lipnet} on GRID and large-scale YouTube training~\cite{shillingford2018large} established end-to-end CTC decoding.
LRW~\cite{chung2016lipreading} introduced unconstrained word-level lip reading; sentence-level LRS2~\cite{chung2017lip} and LRS3~\cite{afouras2018lrs3} enabled sequence modeling at scale.
Conformer architectures~\cite{gulati2020conformer,chang2024conformer} combine convolution and self-attention for local and global temporal modeling, becoming the backbone of modern audio-visual and visual-only systems.

\textbf{Audio-visual and efficient VSR.}
AVEC~\cite{burchi2023avec} extends the Efficient Conformer with a ResNet visual frontend, inter-CTC losses, and patch attention for robust audio-visual recognition; we adapt its visual pathway for cross-lingual transfer.
Multilingual systems such as MultiVSR~\cite{prajwal2025scaling} and XLAVS-R~\cite{han2024xlavs} demonstrate cross-lingual representation learning, while AV-HuBERT~\cite{shi2022learning} and Auto-AVSR~\cite{ma2023auto} leverage self-supervised pre-training and pseudo-labeling.

\textbf{Transfer learning and low-resource VSR.}
English-to-Japanese transfer reduces CER from 0.277 to 0.197 with limited target data~\cite{kondo2024inter}.
Whisper-adapted lip readers~\cite{prajwal2024speech} and auto-labeled corpora~\cite{yeo2024visual} further reduce data requirements.
Cross-lingual domain adaptation for Romanian~\cite{manescu2023end} and cross-modal distillation~\cite{takashima2021unsupervised} address vocabulary shift.
Our work differs by targeting \emph{cross-lingual} transfer (Latin $\rightarrow$ Brahmic/Semitic) with explicit transliteration-based script normalization, systematic ablations, and benchmarks on LipBengal and LRW-AR.

\textbf{Non-Latin VSR datasets and benchmarks.}
LipBengal~\cite{sahed2025lipbengal} provides 150 Bengali speakers, 54 phoneme/letter/symbol classes, and a 503-word vocabulary (363{,}150 utterances); LRW-AR~\cite{daou2025cross} offers 20{,}000 Arabic word clips across 100 classes.
IPA-based Bengali phonetic mappings~\cite{fatema2024ipa} inform our transliteration rules.
To our knowledge, the only published recognition results on these corpora are LipNet on LipBengal (84.6\% at phoneme/fewer-class granularity)~\cite{sahed2025lipbengal} and a visual--geometric fusion model on LRW-AR (85.85\% with a graph-attention landmark head)~\cite{daou2025cross}; neither dataset paper systematically compares transfer strategies, preprocessing pipelines, or optimization schedules under a shared codebase, and we are not aware of any cross-lingual VSR method that reports visual-only transfer results on either benchmark, the gap our evaluation protocol targets.
Bengali IPA transcription resources~\cite{fatema2024ipa} motivate phonetically grounded label normalization for Brahmic orthographies; we implement deterministic FST transliteration for visual-only, cross-lingual VSR with reproducible rule tables.

\textbf{Connectionist temporal classification.}
CTC~\cite{assael2016lipnet,shillingford2018large} enables frame-to-sequence learning without explicit alignments, making it well suited to variable-length lip video.
Integrating CTC with Conformer encoders yields state-of-the-art visual speech benchmarks~\cite{chang2024conformer}.
We adopt CTC over transliterated character sequences to unify decoding across script families within a single Latin output alphabet.

\section{Method}
\label{sec:method}

\subsection{Overview}
\begin{figure*}[t]
  \centering
  \includegraphics[width=\linewidth]{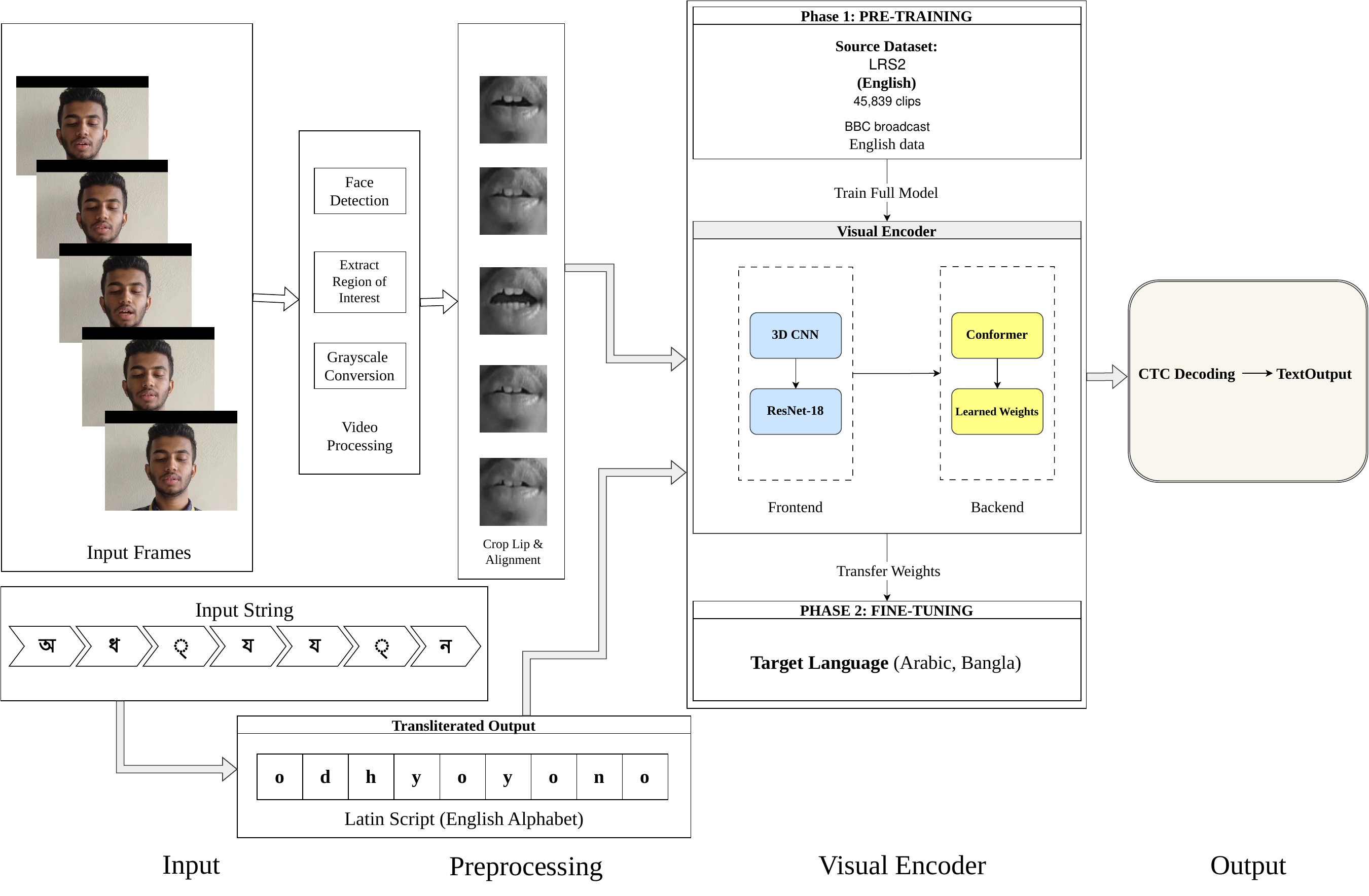}
  \caption{Cross-lingual VSR transfer pipeline. Input frames are preprocessed (face detection, lip-ROI extraction, grayscale), encoded by a Visual Efficient Conformer initialized from Burchi and Timofte's public LRS2 checkpoint~\cite{burchi2023avec,chung2017lip} (Phase~1: 45{,}839 English clips; 3D~CNN~+~ResNet-18 frontend, Conformer backend), and the transferred encoder is fine-tuned on Arabic/Bengali targets (Phase~2). Native labels are normalized to a shared Latin alphabet via script-aware transliteration before CTC decoding.}
  \label{fig:pipeline}
\end{figure*}

Figure~\ref{fig:pipeline} illustrates our cross-lingual transfer pipeline.
An English-pretrained Visual Efficient Conformer encoder extracts script-independent lip dynamics; script-specific heads decode transliterated labels for Bengali and Arabic targets.
Training proceeds in two phases: (1) freeze the encoder for 3--5 epochs while adapting classification heads to target vocabularies; (2) joint fine-tuning with differential learning rates (encoder at $0.2\times$, head at $1.0\times$ base rate).

\subsection{Datasets and Preprocessing}
\label{sec:preprocessing}

We evaluate on two non-Latin benchmarks (Table~\ref{tab:datasets}).
The visual encoder initializes from Burchi and Timofte's publicly released LRS2-trained Visual-CE checkpoint~\cite{burchi2023avec,chung2017lip}; we do not pretrain on LRS3 or run our own LRS2 training.
\textbf{LipBengal}~\cite{sahed2025lipbengal} contains 363{,}150 utterances over 503 closed-vocabulary words from 150 speakers (138 male, 12 female) in uncontrolled environments. We adopt the dataset's speaker-disjoint split: 90 train / 30 validation / 30 test speakers (60/20/20), so no speaker appears in more than one split.
Source video is 720p at 30\,fps; utterance lengths span 5--45 frames before resampling.
\textbf{LRW-AR}~\cite{daou2025cross} provides 20{,}000 YouTube news clips over 100 Arabic word classes from 36 speakers, split 16k/2k/2k; each clip includes word boundary annotations for temporal alignment.

\begin{table}[t]
  \centering
  \small
  \setlength{\tabcolsep}{4pt}
  \begin{tabular}{@{}llccc@{}}
    \toprule
    Dataset & Language (script) & Level & Vocab & Clips \\
    \midrule
    \multicolumn{5}{@{}l}{\emph{Source / pretraining (Latin)}} \\
    GRID & English (Latin) & sent. & 51 & 34{,}000 \\
    LRW~\cite{chung2016lipreading} & English (Latin) & word & 500 & 500{,}000 \\
    LRS2 & English (Latin) & sent. & 41k+ & 45{,}839 \\
    LRS3 & English (Latin) & sent. & 51k+ & 151{,}819 \\
    \midrule
    \multicolumn{5}{@{}l}{\emph{Target (non-Latin, low-resource)}} \\
    LRW-AR & Arabic (Semitic) & word & 100 & 20{,}000 \\
    LipBengal & Bengali (Brahmic) & word & 503 & 363{,}150 \\
    \bottomrule
  \end{tabular}
  \caption{Datasets in this study. We transfer from the public LRS2-trained Visual-CE checkpoint (45{,}839 clips); LRS3 and other English rows are listed for scale context only. The two non-Latin targets are low-resource and typologically distinct. ``Clips'' lists total labeled utterances.}
  \label{tab:datasets}
\end{table}

\begin{figure}[t]
  \centering
  \includegraphics[width=0.85\linewidth]{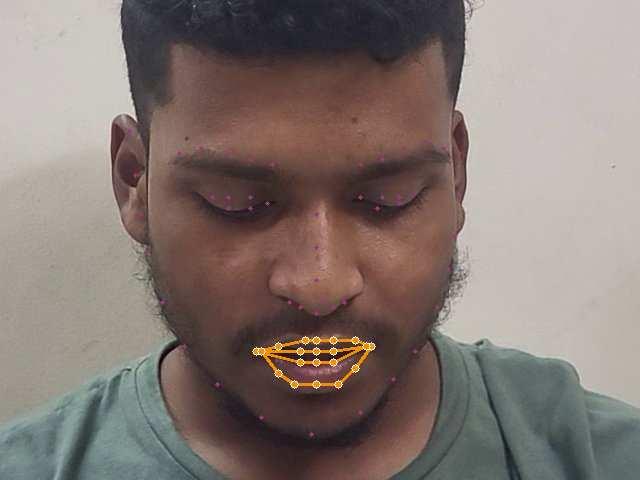}
  \caption{Lip ROI extraction: face detection, landmark localization, grayscale conversion, and standardized crop.}
  \label{fig:roi}
\end{figure}

\textbf{Unified lip-ROI pipeline.}
All corpora share an identical preprocessing chain (Figure~\ref{fig:roi}) to ensure fair cross-dataset comparison.
\textbf{Face detection.} MediaPipe BlazeFace~\cite{lugaresi2019mediapipe} performs primary face localization on $192{\times}192$ inputs, returning six canonical landmarks per face with real-time throughput.
MediaPipe Face Mesh supplements this with 468 3D landmarks for dense mouth geometry.
\textbf{Landmark refinement.} FAN (Face Alignment Network)~\cite{bulat2017far} provides auxiliary 2D landmark refinement under pose variation, occlusion, and low light; detections from BlazeFace and FAN are cross-validated, and frames failing confidence or geometric consistency checks are flagged for review.
\textbf{Lip ROI extraction.} Outer-lip corners and lip-boundary landmarks define a dynamic bounding box:
$\text{width} = 1.5\,(x_{\mathrm{right}} - x_{\mathrm{left}})$,
$\text{height} = 1.8\,(y_{\mathrm{bottom}} - y_{\mathrm{top}})$,
capturing coarticulatory context around the mouth.
Crops are converted to grayscale, resized to $135{\times}280$, and temporally resampled to 25\,fps to match the Visual-CE training regime.

\textbf{Dataset-specific adaptations.}
For LipBengal, variable native frame rates are normalized before downsampling from 720p source frames; background noise and compression artifacts are mitigated with light spatial filtering while preserving lip texture.
For LRW-AR, word-boundary annotations trim clips to labeled segments; multi-speaker phonetic variation across 36 speakers motivates speaker-independent batching during training.
\textbf{Temporal padding.} Shorter clips are zero-padded and longer sequences truncated so batch tensors share compatible dimensions for the 3D convolutional frontend.
\textbf{Augmentation.} We apply horizontal flips, $\pm5^\circ$ rotation, brightness/contrast jitter, and stochastic temporal cropping with mild speed perturbation to improve robustness to camera angle, illumination, and speaking rate, critical for LipBengal's in-the-wild capture conditions.

\subsection{Script Normalization via Transliteration}
\label{sec:transliteration}

Native Bengali and Arabic labels create large CTC output spaces and sparse character n-grams.
We normalize both scripts to Latin transliterations \emph{before} training, decoupling visual feature learning from script-specific Unicode tokenization.

\textbf{Motivation.}
Direct Bengali Unicode decoding on LipBengal yields 100.18\% WER (Table~\ref{tab:preprocess}), effectively random performance, because the grapheme inventory exceeds practical CTC vocabulary sizes and conjunct formation produces long, rare token sequences.
Transliteration compresses labels into phonetically transparent Latin strings shared across our pipeline, enabling a single decoder alphabet and fair comparison with English-pretrained checkpoints.

\begin{table}[t]
  \centering
  \small
  \begin{tabular}{@{}lcc@{}}
    \toprule
    Preprocessing & WER (\%) & CER (\%) \\
    \midrule
    Raw Bengali Unicode & 100.18 & 99.77 \\
    FST transliteration & 64.95 & 52.73 \\
    \bottomrule
  \end{tabular}
  \caption{Preprocessing ablation on LipBengal (frontend transfer, no LR tuning). Transliteration alone reduces WER by 35.23 points. \emph{Note:} both rows use the 100-epoch ablation budget. The 63.00\% frontend-transfer row in Table~\ref{tab:main} reflects the full training protocol.}
  \label{tab:preprocess}
\end{table}

\textbf{Bengali romanization.}
We map Bengali graphemes to Latin equivalents following phonetic romanization conventions (e.g., \textit{bangla}, \textit{manush}, \textit{shiksha}).
Conjunct consonants (e.g., \textit{ksh}, \textit{ngk}) are expanded via context rules: a consonant cluster is resolved only after scanning adjacent characters and vowel signs (\textit{kar}), because Bengali conjuncts are compositional rather than atomic Unicode codepoints.
Retroflex (\textit{ṭ}, \textit{ḍ}) and dental (\textit{t}, \textit{d}) pairs receive distinct Latin digraphs to preserve phonemic contrasts relevant to lip shape.

\textbf{Arabic Arabish.}
Arabic labels convert to Arabish, a widely used Latin chat transliteration, where emphatic and pharyngeal consonants map to digits (ayn $\rightarrow$ \textit{3}, hah $\rightarrow$ \textit{7}) and long vowels extend digraphs (e.g., \textit{al7akuma}, \textit{m7ammad}).
Hamza variants, ta marbuta, and sun letter assimilation in definite articles (\textit{al-}) are handled with prefix-sensitive rewrite rules so that surface forms remain consistent with pronunciation despite absent diacritics in broadcast text.
Table~\ref{tab:translit} gives representative conversions.

\begin{table}[t]
  \centering
  \small
  \setlength{\tabcolsep}{5pt}
  \begin{tabular}{@{}lll@{}}
    \toprule
    Script & Transliteration & Meaning \\
    \midrule
    Bengali & \textit{bangla} & Bengali \\
    Bengali & \textit{manush} & people \\
    Bengali & \textit{shiksha} & education \\
    Bengali & \textit{suurj} & sun \\
    Bengali & \textit{khabar} & food \\
    \midrule
    Arabic & \textit{al7akuma} & government \\
    Arabic & \textit{m7ammad} & Mohammed \\
    Arabic & \textit{3abd} & Abdul \\
    Arabic & \textit{aljazira} & Al Jazeera \\
    Arabic & \textit{qal} & said \\
    \bottomrule
  \end{tabular}
  \caption{Representative dataset words after script-aware transliteration~\cite{sahed2025lipbengal,daou2025cross}. Native labels map to a shared Latin alphabet: Bengali conjuncts collapse to digraphs (\textit{ksh} in \textit{shiksha}), and Arabic pharyngeals map to digits (\textit{3}=ayn in \textit{3abd}, \textit{7}=hah in \textit{al7akuma}).}
  \label{tab:translit}
\end{table}

\textbf{Finite-state transliteration.}
Both script converters are deterministic, context-aware finite-state transliterators applied at label-ingestion time (Figure~\ref{fig:pipeline}).
Each operates in three steps:
(1)~\textbf{Unicode normalization}: NFC composition and removal of zero-width joiners/non-joiners that affect conjunct rendering but not pronunciation;
(2)~\textbf{context-aware rewriting}: per-character rule tables (54 Bengali phoneme/letter/symbol classes; 28 Arabic letter classes plus digraph exceptions) applied with rules conditioned on neighboring characters, e.g., Bengali vowel signs following consonants and Arabic definite-article assimilation;
(3)~\textbf{cleanup}: removal of illegal Latin sequences and duplicate characters from ambiguous decompositions.
Because the mapping is deterministic, every label receives the same transliteration across train/val/test splits, and the rules live in editable tables separate from training code, supporting reproducible relabeling.

\textbf{CTC vocabulary.}
Transliterated strings define the CTC character inventory ($|\mathcal{V}| \approx 30$ Latin symbols plus word-boundary markers for LipBengal; $|\mathcal{V}| \approx 35$ for LRW-AR Arabish).
Word-level classification heads remain closed-vocabulary over the 503- and 100-word lexicons respectively.

\subsection{Architecture and Training}
Our Visual-CE model ($\sim$40M parameters) comprises a 3D convolutional + ResNet-18 visual frontend, an Efficient Conformer encoder (6+1 blocks with multi-head attention and depthwise convolution), and a CTC decoder over the transliterated vocabulary (the visual-encoder block in Figure~\ref{fig:pipeline}).
The visual frontend outputs 512-dimensional frame features; the encoder applies macaron-style feed-forward, self-attention, and depthwise convolution modules following the Conformer design~\cite{gulati2020conformer}.
Inter-CTC supervision at intermediate blocks stabilizes sequence learning~\cite{burchi2023avec}.
The encoder initializes from Burchi and Timofte's public LRS2 Visual-CE checkpoint~\cite{burchi2023avec,chung2017lip}; target heads are trained from scratch.

\textbf{Transfer strategies.}
We compare training from scratch, \emph{frontend transfer} (freeze backend, adapt visual encoder + head), and \emph{backend transfer} (freeze frontend, adapt decoder only).
\textbf{Encoder freezing.} Encoder weights remain fixed for 0, 3, or 10 initial epochs before joint optimization.
\textbf{Optimization.} AdamW with cosine schedule, base LR $10^{-4}$ (varied by multipliers $\{0.1, 0.5, 1.0\}$), weight decay 0.05, 100 warmup steps, gradient clipping, and EMA tracking.
Table~\ref{tab:hyper} lists the full transfer configuration.
Peak LR during differential fine-tuning is $5{\times}10^{-5}$ with encoder scale 0.2; training runs up to 600 epochs with early stopping on validation accuracy.

\begin{table}[t]
  \centering
  \small
  \begin{tabular}{@{}ll@{}}
    \toprule
    Parameter & Value \\
    \midrule
    Source model & LRS2 Visual-CE~\cite{burchi2023avec} \\
    Encoder freeze epochs & 0--5 (dataset-dependent) \\
    Encoder / head LR scale & 0.2 / 1.0 \\
    Peak / min learning rate & $5{\times}10^{-5}$ / $5{\times}10^{-6}$ \\
    Optimizer & AdamW (wd 0.05) \\
    Schedule & Cosine + 100 warmup steps \\
    Total epochs & 600 \\
    \bottomrule
  \end{tabular}
  \caption{Transfer learning hyperparameters for LipBengal and LRW-AR.}
  \label{tab:hyper}
\end{table}

\subsection{LLM Use Disclosure}
Large language models were used during manuscript preparation for grammar editing and LaTeX formatting assistance.
We verified all technical claims, experimental results, tables, and citations against primary sources and experimental logs.
No LLM generated experimental code, hyperparameters, FST rules, or numerical results reported here.
We accept full responsibility for the accuracy and originality of all content.

\section{Experiments}
\label{sec:experiments}

We benchmark cross-lingual transfer under a unified experimental protocol on LRW-AR and LipBengal, systematically disentangling the effects of transfer strategy, optimization, and preprocessing.
The protocol is designed to address four central aspects: the degree to which a visual frontend can be reliably transferred across typologically distinct scripts, the relative predominance of encoder-freeze scheduling versus learning-rate configuration in governing adaptation dynamics, the comparative efficacy of script-aware preprocessing versus architectural tuning in low-resource regimes, and the dominant failure modes that arise during transfer together with their potential recoverability.

\subsection{Setup}
All models use the Visual Efficient Conformer-CE architecture with CTC loss.
We report word accuracy (top-1 and top-$K$) and word error rate (WER) on held-out test splits.
Experiments run on NVIDIA RTX~3060 GPUs (12\,GB); inference latency is measured at batch size 64 over 50 batches with 5 warmup iterations.
Ablations vary a single factor with the remaining optimizations disabled, trained to 100 epochs, to isolate each effect; the proposed configuration combines all optimizations, which is why its numbers (LRW-AR 20.23\%, LipBengal 54.19\% WER) differ from individual ablation rows.
Code, preprocessing scripts, and FST rule tables will be made publicly available.

\subsection{Main Results}
Table~\ref{tab:main} summarizes best configurations after transfer learning, learning-rate tuning, and preprocessing optimization.
On LRW-AR, our model achieves 79.77\% top-1 accuracy (20.23\% WER, 15.97\% CER), improving 9.01 points WER over scratch training (29.24\%) and 2.75 points over frontend transfer alone (22.98\%); here the best setting is frontend transfer at learning-rate $1.0\times$, so 20.23\% is directly recoverable from the learning-rate ablation (Table~\ref{tab:lr}).
On LipBengal, we obtain 45.83\% top-1 accuracy (54.19\% WER, 42.68\% CER), a 28.90-point WER reduction versus scratch (83.09\%) and 8.81 points over frontend transfer (63.00\%).
The best LipBengal configuration combines all components that help individually (frontend transfer, transliteration, learning-rate $1.0\times$, and 3-epoch encoder freezing), jointly trained to convergence, which is why it falls below any single-factor ablation row (Tables~\ref{tab:lr}, \ref{tab:main}).

\textbf{Comparison with prior work.}
The only published recognition results on these benchmarks use different settings, so we report them for context rather than as head-to-head baselines.
On LRW-AR, a visual--geometric fusion model attains 85.85\% accuracy~\cite{daou2025cross} by adding a graph-attention network over tracked lip landmarks and an Arabic-tuned cross-attention head; our 79.77\% uses visual features only with no language-specific engineering, so the $\sim$6-point gap is expected and isolates the cost of script-agnostic transfer.
On LipBengal, the only prior result we are aware of is LipNet at 84.6\% accuracy~\cite{sahed2025lipbengal} at phoneme/fewer-class granularity; we instead report the first word-level benchmark over the full 503-word vocabulary, a substantially harder task, so the two are not directly comparable.

Top-$K$ accuracy serves as an error-source diagnostic rather than a performance claim (Table~\ref{tab:topk}): it measures how often the correct word survives in the candidate list when top-1 fails on visually ambiguous words.
LRW-AR reaches 94.64\% top-10 accuracy (+14.87 points over top-1); LipBengal reaches 74.73\% top-10 (+28.90 points), implying that many errors are recoverable by shallow language-model reranking over the closed vocabulary.
Backend transfer on LRW-AR shows a large top-1 to top-10 gap (+29.85 points at 62.69\% top-1), indicating preserved visual discriminability with weak final classification, consistent with our finding that decoders do not transfer across languages.

\begin{table}[t]
  \centering
  \small
  \begin{tabular}{@{}lcccc@{}}
    \toprule
    Dataset & Exp. & Top-1 & Top-5 & Top-10 \\
    \midrule
    \multirow{3}{*}{LRW-AR}
      & Scratch & 70.76 & 89.23 & 92.49 \\
      & Frontend transfer & 77.02 & 92.34 & 94.54 \\
      & \textbf{Ours (best)} & \textbf{79.77} & \textbf{91.49} & \textbf{94.64} \\
    \midrule
    \multirow{3}{*}{LipBengal}
      & Scratch & 17.13 & 36.82 & 44.85 \\
      & Frontend transfer & 37.05 & 61.56 & 69.10 \\
      & \textbf{Ours (best)} & \textbf{45.83} & \textbf{60.42} & \textbf{74.73} \\
    \bottomrule
  \end{tabular}
  \caption{Top-$K$ word accuracy (\%). Large top-1 to top-10 gaps motivate reranking at deployment.}
  \label{tab:topk}
\end{table}

\begin{table}[t]
  \centering
  \small
  \begin{tabular}{@{}lccc@{}}
    \toprule
    Dataset & Method & WER (\%) & CER (\%) \\
    \midrule
    \multirow{4}{*}{LRW-AR}
      & Scratch & 29.24 & 23.41 \\
      & Frontend transfer & 22.98 & 17.97 \\
      & Backend transfer & 37.31 & 30.74 \\
      & \textbf{Ours (best)} & \textbf{20.23} & \textbf{15.97} \\
    \midrule
    \multirow{4}{*}{LipBengal}
      & Scratch & 83.09 & 72.43 \\
      & Frontend transfer & 63.00 & 50.93 \\
      & Backend transfer & 82.22 & 70.83 \\
      & \textbf{Ours (best)} & \textbf{54.19} & \textbf{42.68} \\
    \bottomrule
  \end{tabular}
  \caption{Performance on LRW-AR and LipBengal ($\sim$40M parameters). Best row includes optimized LR, freezing, and preprocessing.}
  \label{tab:main}
\end{table}

\subsection{Ablation Studies}

\textbf{Transfer strategy.}
Frontend transfer consistently outperforms backend transfer on both datasets (Table~\ref{tab:main}).
Backend transfer on LRW-AR (37.31\% WER) is \emph{worse} than scratch (29.24\%), indicating language-specific decoders do not transfer across vocabularies. Visual frontend features generalize across scripts.

\textbf{Learning rate.}
Learning rate has the largest impact among all ablated factors (Table~\ref{tab:lr}).
Increasing the LR multiplier from 0.1 to 1.0 reduces WER by 20.13 points on LRW-AR and 15.80 points on LipBengal, challenging the assumption that low-resource tasks require conservative rates.

\begin{table}[t]
  \centering
  \small
  \begin{tabular}{@{}ccc@{}}
    \toprule
    LR mult. & LRW-AR WER (\%) & LipBengal WER (\%) \\
    \midrule
    0.1 & 40.36 & 75.11 \\
    0.5 & 22.58 & 68.21 \\
    1.0 & \textbf{20.23} & \textbf{59.31} \\
    \bottomrule
  \end{tabular}
  \caption{Learning rate ablation (base $10^{-4}$). Full rate yields lowest WER on both datasets.}
  \label{tab:lr}
\end{table}

\textbf{Encoder freezing.}
On LRW-AR (high-resource, $\sim$160 train clips/class), no freezing (0 epochs) is optimal (70.81\% acc).
On LipBengal ($\sim$20 samples/class), 3-epoch freezing yields best accuracy (32.89\%), balancing head adaptation with representation preservation.

\textbf{Preprocessing.}
Transliteration alone improves LipBengal WER by 35.23 points over raw Bengali Unicode (100.18\% $\rightarrow$ 64.95\%), exceeding the marginal gain from backend transfer.
Combined with frontend transfer and LR tuning, preprocessing is the highest-leverage intervention for complex non-Latin scripts.

\textbf{Preprocessing vs.\ model contribution.}
Transliteration only aligns the label space; it cannot teach the encoder Bengali or Arabic lip dynamics, so gains are not reducible to preprocessing.
Two results isolate the model-side contribution.
First, on LRW-AR our transfer~+~LR protocol reduces WER from 29.24\% (scratch) to 20.23\% under \emph{identical} preprocessing, a 9.01-point gain attributable to visual-encoder adaptation rather than label normalization.
Second, the learning-rate ablation (Table~\ref{tab:lr}) produces a 15.80-point LipBengal WER swing with preprocessing held constant, directly quantifying encoder adaptation independent of label-space alignment.

\subsection{Inference Efficiency}
Average inference time is 3.98\,ms per clip (251 clips/s, $\pm0.1$\,ms across datasets) on RTX~3060.
Because each clip corresponds to roughly one second of video at 25\,fps, the system runs about two orders of magnitude above real time, leaving ample headroom for streaming and multi-stream captioning on consumer hardware without dataset-specific optimization.

\subsection{Error Analysis}
\label{sec:error}

We categorize test-set failures into three typologies using manual inspection of misclassified clips, phoneme-to-viseme groupings (Table~\ref{tab:viseme}), and edit-distance analysis between predicted and gold transliterations.
Table~\ref{tab:errors} gives one representative case per typology.

\begin{table}[t]
  \centering
  \small
  \setlength{\tabcolsep}{4pt}
  \begin{tabular}{@{}llcc@{}}
    \toprule
    Category & True $\rightarrow$ Pred. & Vis.\ Sim. & Edit Dist. \\
    \midrule
    \multirow{2}{*}{Viseme confusion}
      & \textit{kolom} $\rightarrow$ \textit{gorom} & 1.00 & 2 \\
      & \textit{baba} $\rightarrow$ \textit{mama} & 1.00 & 2 \\
    \midrule
    \multirow{2}{*}{Segmentation}
      & \textit{odhyoyono} $\rightarrow$ \textit{nasta} & 0.00 & 9 \\
      & \textit{ada} $\rightarrow$ \textit{chasha} & 0.17 & 4 \\
    \midrule
    \multirow{2}{*}{Near-miss (top-$K$)}
      & \textit{obosan} $\rightarrow$ \textit{kamona} & 0.00 & 5 \\
      & \textit{angur} $\rightarrow$ \textit{ekhon} & 0.00 & 5 \\
    \bottomrule
  \end{tabular}
  \caption{Representative LipBengal errors (values from our error analysis). Viseme pairs share lip trajectories (similarity 1.00, k/g velar and b/m bilabial); segmentation failures show large edit distance from length mismatch; near-misses place the gold label at rank~2 (recoverable within top-$K$).}
  \label{tab:errors}
\end{table}

\begin{table}[t]
  \centering
  \small
  \begin{tabular}{@{}lll@{}}
    \toprule
    Viseme group & Phonemes & Articulation \\
    \midrule
    Bilabial & p, b, m, ph, bh & Lips together \\
    Dental/alveolar & t, d, th, dh, n & Tongue at teeth \\
    Retroflex & \textit{ṭ}, \textit{ḍ} & Tongue curled back \\
    Velar & k, kh, g, gh & Back of tongue raised \\
    \bottomrule
  \end{tabular}
  \caption{Bengali phoneme-to-viseme groupings used for error attribution.}
  \label{tab:viseme}
\end{table}

\begin{figure}[t]
  \centering
  \includegraphics[width=\linewidth]{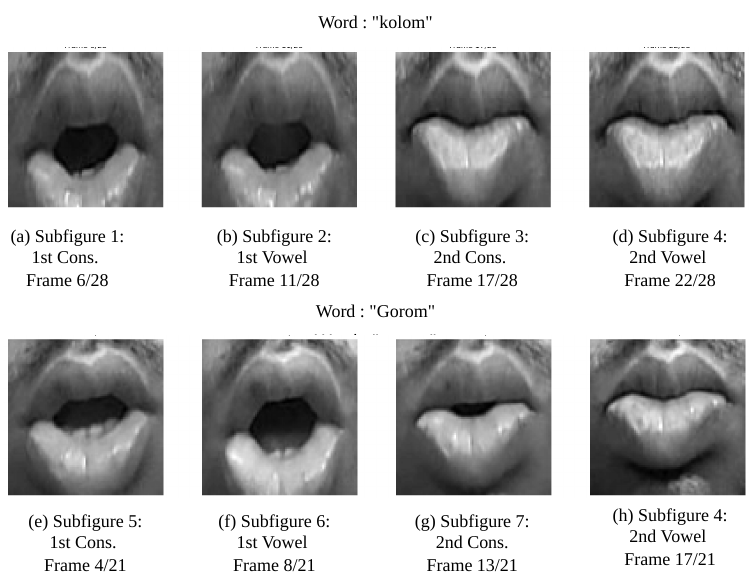}
  \caption{Viseme ambiguity in Bengali. Consonant/vowel onset frames for ``kolom'' (top) and ``gorom'' (bottom) trace near-identical lip trajectories (visual similarity 1.00) despite being phonetically distinct words, illustrating homophenous, visually confusable pairs.}
  \label{fig:viseme}
\end{figure}

\textbf{Viseme confusion (inherently ambiguous pairs).}
Many Bengali errors arise when words share articulatory place but differ in manner or voicing invisible to lip video.
Pairs such as \textit{kolom}/\textit{gorom} (velar \textit{k}/\textit{g} swap) and \textit{baba}/\textit{mama} (bilabial \textit{b}/\textit{m} swap) achieve visual similarity 1.00, identical lip trajectories despite distinct meanings (Figure~\ref{fig:viseme}).
These are fundamental VSR limits, not model defects; no amount of transfer learning resolves homophenous consonants without external language models or speaker-specific calibration.

\textbf{Short-word and reduplication errors (\textit{ada}, \textit{dada}, \textit{baba}).}
A distinct failure mode affects short, morphologically simple words built from repeated open syllables.
The Bengali word \textit{ada} (``ginger'') was frequently confused with longer candidates such as \textit{chasha} (visual similarity 0.17, edit distance 4), consistent with \emph{CTC over-segmentation}: the model emits extra blank and character frames at word boundaries, effectively ``stretching'' a 3-character label into a 6-character hypothesis.
Similarly, \textit{dada} (``elder brother''), a reduplicated CVCV pattern, was misread as \textit{ada} or \textit{baba} because the repeated dental stop \textit{d} produces a nearly closed-mouth hold indistinguishable from a single stop followed by a short vowel; CTC collapse then deletes or duplicates the medial consonant.
These errors correlate with clip lengths under 12 frames ($<$0.5\,s at 25\,fps), where temporal resolution is insufficient to resolve stop release and vowel onset.
Arabic LRW-AR exhibits analogous failures on short Arabish strings sharing \textit{a}-vowel templates (e.g., \textit{3abd}/\textit{3ala}), where pharyngeal \textit{3} is visually subtle and vowel-only frames dominate the sequence.

\textbf{Place \emph{vs.}\ tongue posture.}
Bengali distinguishes dental (\textit{t}, \textit{d}) and retroflex (\textit{ṭ}, \textit{ḍ}) consonants orthographically, but the lips do not reveal the tongue-blade posture that separates them, so these contrasts are inherently invisible to visual-only VSR~\cite{chung2017lip}.
In practice our observed confusions are dominated by velar (\textit{kolom}/\textit{gorom}, \textit{kola}/\textit{gola}) and bilabial (\textit{baba}/\textit{mama}, \textit{pa}/\textit{ma}) minimal pairs (Tables~\ref{tab:errors}, \ref{tab:viseme}), indicating the model recovers gross place of articulation from the lips but not the finer tongue postures and voicing that distinguish such pairs.

\textbf{Segmentation and temporal misalignment.}
Long compound labels (e.g., \textit{odhyoyono} $\rightarrow$ \textit{nasta}, edit distance 9, visual similarity 0.00) indicate boundary detection failures rather than phonetic confusion: the encoder attends to a sub-span of the utterance or merges adjacent words when speakers coarticulate across syllable boundaries.
LRW-AR boundary annotations reduce but do not eliminate this class because YouTube compression and head motion desynchronize lip landmarks from annotated frames.

\textbf{Near-miss rankings (recoverable errors).}
For \textit{obosan}$\rightarrow$\textit{kamona} and \textit{angur}$\rightarrow$\textit{ekhon}, the gold label ranked second with low visual similarity, implying the visual encoder extracted discriminative motion but the linear CTC head miscalibrated logits.
The 14.87- and 28.90-point top-1 to top-10 gaps (Table~\ref{tab:topk}) confirm that $\sim$15--30\% of LipBengal and LRW-AR errors are reranking problems solvable with shallow language-model priors over the closed 503/100-word vocabularies rather than architectural changes.

\subsection{Broader Impact and Data Statement}
Inclusive VSR benefits deaf and hard-of-hearing communities and supports communication in noisy environments.
Cross-lingual transfer reduces the cost of extending lip reading to underserved languages.
Risks include surveillance misuse and biased performance across demographics.
LipBengal is 92\% male (138 of 150 speakers); with only 12 female speakers in the corpus, its 30-speaker test split contains too few female speakers for a statistically reliable per-gender error breakdown, so we report none and flag this skew as a key validity limitation rather than claim gender-balanced performance.
\textbf{Data and licensing.}
We use only public, previously released corpora and collect no new recordings.
Our pretrained encoder is Burchi and Timofte's publicly released LRS2-trained Visual-CE checkpoint~\cite{burchi2023avec,chung2017lip} (BBC content, non-commercial academic use under a signed data-sharing agreement); we do not train our own LRS2 or LRS3 model.
LipBengal~\cite{sahed2025lipbengal} is distributed under CC BY-NC 4.0; its authors report that participants provided written informed consent for non-profit research use.
LRW-AR~\cite{daou2025cross} is released under CC BY-NC-ND; we train on it and apply transliteration but redistribute no derived video, consistent with the NoDerivatives term, and respect the source platform's terms.
We use all corpora under their non-commercial research terms and release only derived preprocessing code and FST rule tables, not video.

\section{Conclusion}
\label{sec:conclusion}

We presented a systematic empirical evaluation of cross-lingual transfer for visual speech recognition, benchmarking English-pretrained Visual Efficient Conformer models on Arabic and Bengali through FST-based transliteration, frontend visual transfer, and controlled hyperparameter sweeps.
On LRW-AR we achieve 20.23\% WER and 15.97\% CER; on LipBengal we report 54.19\% WER and 42.68\% CER, establishing reproducible baselines with real-time inference on consumer GPUs.

Ablations reveal three practical lessons for practitioners extending VSR to non-Latin scripts: (1) transfer visual frontends, not language-specific decoders; (2) prioritize learning-rate tuning over complex encoder-freezing schedules; (3) invest in script-aware preprocessing: FST transliteration yielded 35-point WER reductions on Bengali before any architectural change.
Error analysis further shows that viseme ambiguity, short-word CTC segmentation (\textit{ada}/\textit{dada}), and near-miss top-$K$ rankings account for qualitatively different failure modes, guiding whether future effort should target language-model reranking, temporal modeling, or data collection.

\textbf{Limitations.}
Results are single-run point estimates; we do not report variance across seeds, so our conclusions rest on the large, consistent effects: transfer over scratch (9--29 WER points), learning rate (15--20 points), and preprocessing (35 points), rather than on small margins such as the 2.75-point LRW-AR frontend-to-best gap.
LipBengal WER remains high for deployment; speaker demographics are imbalanced (92\% male, 12 of 150 female); evaluation is closed-vocabulary word classification rather than open-vocabulary sentence recognition; and FST rules cover corpus lexicons but may not generalize to out-of-vocabulary dialectal forms.
Future work includes multi-seed significance testing, language-model reranking over the closed vocabulary (motivated by the large top-1 to top-10 gaps), sentence-level decoding, audio-visual pretraining, larger Bengali corpora, and dialect-aware FST extensions.

{
    \small
    \bibliographystyle{ieeenat_fullname}
    \bibliography{main}

\begin{thebibliography}{23}
\providecommand{\natexlab}[1]{#1}
\providecommand{\url}[1]{\texttt{#1}}
\expandafter\ifx\csname urlstyle\endcsname\relax
  \providecommand{\doi}[1]{doi: #1}\else
  \providecommand{\doi}{doi: \begingroup \urlstyle{rm}\Url}\fi

\bibitem[Afouras et~al.(2018)Afouras, Chung, and Zisserman]{afouras2018lrs3}
Triantafyllos Afouras, Joon~Son Chung, and Andrew Zisserman.
\newblock {LRS3-TED}: A large-scale dataset for visual speech recognition.
\newblock \emph{arXiv preprint arXiv:1809.00496}, 2018.

\bibitem[Assael et~al.(2016)Assael, Shillingford, Whiteson, and
  de~Freitas]{assael2016lipnet}
Yannis~M. Assael, Brendan Shillingford, Shimon Whiteson, and Nando de Freitas.
\newblock {LipNet}: End-to-end sentence-level lipreading.
\newblock \emph{arXiv preprint arXiv:1611.01599}, 2016.

\bibitem[Bulat and Tzimiropoulos(2017)]{bulat2017far}
Adrian Bulat and Georgios Tzimiropoulos.
\newblock How far are we from solving the 2d \& 3d face alignment problem?
\newblock \emph{arXiv preprint arXiv:1703.07332}, 2017.

\bibitem[Burchi and Timofte(2023)]{burchi2023avec}
Maximilian Burchi and Radu Timofte.
\newblock Audio-visual efficient conformer for robust speech recognition.
\newblock In \emph{IEEE/CVF Winter Conf. Appl. Comput. Vis.}, pages 2258--2267,
  2023.

\bibitem[Chang et~al.(2024)Chang, Liao, Serdyuk, Shah, and
  Siohan]{chang2024conformer}
Oscar Chang, Hank Liao, Dmitriy Serdyuk, Ankit Shah, and Olivier Siohan.
\newblock Conformer is all you need for visual speech recognition.
\newblock In \emph{IEEE Int. Conf. Acoust., Speech Signal Process.}, pages
  10136--10140, 2024.

\bibitem[Chung and Zisserman(2016)]{chung2016lipreading}
Joon~Son Chung and Andrew Zisserman.
\newblock Lip reading in the wild.
\newblock In \emph{Asian Conf. Comput. Vis. (ACCV)}, pages 87--103, 2016.

\bibitem[Chung et~al.(2017)Chung, Senior, Vinyals, and Zisserman]{chung2017lip}
Joon~Son Chung, Andrew Senior, Oriol Vinyals, and Andrew Zisserman.
\newblock Lip reading sentences in the wild.
\newblock In \emph{IEEE Conf. Comput. Vis. Pattern Recog.}, 2017.

\bibitem[Daou et~al.(2025)Daou, Ben-Hamadou, Rekik, and Kallel]{daou2025cross}
S. Daou, A. Ben-Hamadou, A. Rekik, and A. Kallel.
\newblock Cross-attention fusion of visual and geometric features for
  large-vocabulary arabic lipreading.
\newblock \emph{Technologies}, 13\penalty0 (1):\penalty0 26, 2025.

\bibitem[Fatema et~al.(2024)]{fatema2024ipa}
Kanij Fatema et~al.
\newblock {IPA} transcription of bengali texts.
\newblock \emph{arXiv preprint arXiv:2403.20084}, 2024.

\bibitem[Gulati et~al.(2020)]{gulati2020conformer}
Anmol Gulati et~al.
\newblock Conformer: Convolution-augmented transformer for speech recognition.
\newblock \emph{arXiv preprint arXiv:2005.08100}, 2020.

\bibitem[Han et~al.(2024)Han, Anwar, Pino, Hsu, Carpuat, Shi, and
  Wang]{han2024xlavs}
HyoJung Han, Mohamed Anwar, Juan Pino, Wei-Ning Hsu, Marine Carpuat, Bowen Shi,
  and Changhan Wang.
\newblock {XLAVS-R}: Cross-lingual audio-visual speech representation learning
  for noise-robust speech perception.
\newblock In \emph{Proc. Annu. Meeting Assoc. Comput. Linguistics (ACL)}, pages
  12896--12911, 2024.

\bibitem[Kim et~al.(2023)Kim, Yeo, Choi, and Ro]{kim2024lip}
Minsu Kim, Jeong~Hun Yeo, Jeongsoo Choi, and Yong~Man Ro.
\newblock Lip reading for low-resource languages by learning and combining
  general speech knowledge and language-specific knowledge.
\newblock In \emph{Int. Conf. Comput. Vis.}, pages 15359--15371, 2023.

\bibitem[Kondo and Tamura(2024)]{kondo2024inter}
Fumiya Kondo and Satoshi Tamura.
\newblock Inter-language transfer learning for visual speech recognition toward
  under-resourced environments.
\newblock In \emph{Proc. SIGUL@LREC-COLING}, pages 149--154, 2024.

\bibitem[Lugaresi et~al.(2019)]{lugaresi2019mediapipe}
Camillo Lugaresi et~al.
\newblock {MediaPipe}: A framework for building perception pipelines.
\newblock In \emph{Workshop on CV for AR/VR at CVPR}, 2019.

\bibitem[Ma et~al.(2023)Ma, Haliassos, Fernandez-Lopez, Chen, Petridis, and
  Pantic]{ma2023auto}
Pingchuan Ma, Alexandros Haliassos, Adriana Fernandez-Lopez, Hongjie Chen,
  Stavros Petridis, and Maja Pantic.
\newblock {Auto-AVSR}: Audio-visual speech recognition with automatic labels.
\newblock In \emph{IEEE Int. Conf. Acoust., Speech Signal Process.}, pages
  1--5, 2023.

\bibitem[M{\u{a}}nescu et~al.(2023)M{\u{a}}nescu, Sm{\u{a}}du, Avram, Cercel,
  and Pop]{manescu2023end}
E-C. M{\u{a}}nescu, R-A. Sm{\u{a}}du, A-M. Avram, D-C. Cercel, and Florin Pop.
\newblock End-to-end lip reading in romanian with cross-lingual domain
  adaptation and lateral inhibition.
\newblock \emph{arXiv preprint arXiv:2310.04858}, 2023.

\bibitem[Prajwal et~al.(2024)Prajwal, Afouras, and
  Zisserman]{prajwal2024speech}
K.~R. Prajwal, Triantafyllos Afouras, and Andrew Zisserman.
\newblock Speech recognition models are strong lip-readers.
\newblock In \emph{Interspeech}, pages 2425--2429, 2024.

\bibitem[Prajwal et~al.(2025)Prajwal, Hegde, and Zisserman]{prajwal2025scaling}
K.~R. Prajwal, Sindhu Hegde, and Andrew Zisserman.
\newblock Scaling multilingual visual speech recognition.
\newblock In \emph{IEEE Int. Conf. Acoust., Speech Signal Process.}, pages
  1--5, 2025.

\bibitem[Sahed et~al.(2025)]{sahed2025lipbengal}
M.~T.~R. Sahed et~al.
\newblock {LipBengal}: Pioneering bengali lip-reading dataset for pronunciation
  mapping through lip gestures.
\newblock \emph{Data in Brief}, 58:\penalty0 111254, 2025.

\bibitem[Shi et~al.(2022)Shi, Hsu, Lakhotia, and Mohamed]{shi2022learning}
Bowen Shi, Wei-Ning Hsu, Kushal Lakhotia, and Abdelrahman Mohamed.
\newblock Learning audio-visual speech representation by masked multimodal
  cluster prediction.
\newblock In \emph{Int. Conf. Learn. Represent. (ICLR)}, 2022.

\bibitem[Shillingford et~al.(2018)]{shillingford2018large}
Brendan Shillingford et~al.
\newblock Large-scale visual speech recognition.
\newblock \emph{arXiv preprint arXiv:1807.05162}, 2018.

\bibitem[Takashima et~al.(2021)]{takashima2021unsupervised}
Yuki Takashima et~al.
\newblock Unsupervised domain adaptation for lip reading based on cross-modal
  knowledge distillation.
\newblock \emph{EURASIP J. Audio, Speech, Music Process.}, 2021\penalty0
  (1):\penalty0 44, 2021.

\bibitem[Yeo et~al.(2024)Yeo, Kim, Watanabe, and Ro]{yeo2024visual}
Jeong~Hun Yeo, Minsu Kim, Shinji Watanabe, and Yong~Man Ro.
\newblock Visual speech recognition for languages with limited labeled data
  using automatic labels from whisper.
\newblock \emph{arXiv preprint arXiv:2309.08535}, 2024.

\end{thebibliography}
}
\end{document}